\documentclass[letterpaper, 10 pt, conference]{ieeeconf}

\IEEEoverridecommandlockouts 
\usepackage{graphics}
\usepackage{amsmath}
\usepackage{amssymb}
\usepackage{booktabs}
\usepackage{cite}
\usepackage{url}
\usepackage[dvipsnames]{xcolor}

\newcommand{\confirm}[1]{}

\title{\LARGE \bf
Benchmarking and Advancing Physical Reasoning\\
in Large Language Models Through Agents
}

\author{Raghavendra Thakur$^{1}$ and Bhavya Thakur$^{1}$
\thanks{$^{1}$Independent researchers. Both authors contributed equally.
        Contact: {\tt i.raghavendra.thakur@gmail.com}}%
}

\begin{document}

\maketitle
\thispagestyle{empty}
\pagestyle{empty}

\begin{abstract}
A robot that handles objects needs some working knowledge of how they
behave, and most language systems were not built for that. We ask whether an
off-the-shelf large language model (LLM), given the right scaffolding, can
act as a physical reasoning engine for robotics without any specialized
training. We built a 200-case benchmark covering ten physics domains from
manipulation and locomotion, and specified nine agent architectures, of which
seven are scored: six LLM agents and one non-LLM simulator used as a
reference. The LLM agents range from plain prompting and chain-of-thought to
retrieval-augmented generation (RAG) and executable Python. A hybrid agent
that combines retrieval, staged derivation, and code execution scores 0.676
on our composite metric, against 0.157 for the vanilla baseline. Its lead
over the Python-only agent is only 0.018, though, and a tool-usage term in
the rubric accounts for all of it: without that term the two agents are tied
at 0.685 and 0.682. All results come from single runs. The data support the
value of a stronger base model, retrieval, executable arithmetic, and a
visible derivation. They do not show that stacking retrieval on code
execution helps. The weakest categories for the best agents are
safety-critical edge cases, grip-force constraints, and elastic deformation;
multi-step problems are among the easiest.
\end{abstract}

\section{Introduction}

A robot working in a home, a warehouse, or a factory has to anticipate
physics all the time. How hard will a box resist when dragged across tile?
How much force can a gripper apply before a ceramic mug cracks? Is the stack
it just built about to fall? We call this ability \emph{physical reasoning}.
When it fails, the result is a dropped object, a spilled liquid, or a
collision.

Robotics has traditionally handled this with control theory, physics-based
simulation, and reinforcement learning. Model-based controllers plan against
analytic dynamics, and model-free policies learn from interaction, usually
inside simulators such as MuJoCo \cite{mujoco} and PyBullet \cite{pybullet}
because real-world trial and error is slow and costly \cite{domainrand}.
Embodied models such as PaLM-E \cite{palme}, RT-2 \cite{rt2}, and SayCan
\cite{saycan} show that one network can combine perception, language, and
control, but they rely on proprietary robot data and tight hardware
integration. That makes it hard to say how much of their success comes from
physical reasoning and how much from memorized robot-specific behavior.

Frontier LLMs are now strong at multi-step reasoning and code generation,
and anyone with an API key can use them. Many textbook physics problems are
within their reach. Whether that carries over to what a robot needs is a
separate question. The output has to be a control-relevant statement about
forces, stability, and safety margins that could be passed to a motion
planner, not a multiple-choice letter.

Existing benchmarks cover parts of this, from the physical commonsense of
PIQA \cite{piqa} to the numerical problems in GSM8K \cite{gsm8k}, MATH
\cite{math}, and Minerva \cite{minerva}. The pattern across them is that
LLMs recognize what kind of problem they are looking at but slip on
arithmetic, units, and combining principles \cite{pot,pal}. A robot needs
more: an instruction that respects friction limits, force constraints,
stability margins, and safety thresholds together. Correct physics attached
to a wrong instruction is, for the robot, the same as wrong physics.

Techniques for making LLM reasoning more structured and reliable
(Section~\ref{sec:related}) were mostly developed outside physics and
robotics. We did not know whether combining them would add up, overlap, or
get in each other's way. The agents we study can also be read as small
neuro-symbolic pipelines. A neural model proposes a physical formulation,
and symbolic components (retrieved formulas and constants, and executable
\texttt{numpy} and \texttt{sympy} code) carry out and check the computation.
The comparison therefore says something about how neural and symbolic parts
might be combined in robot world models.

This paper makes four contributions. (1) A 200-case physical reasoning
benchmark for robotics, with ten domains, three difficulty tiers, four
answer formats, and analytically derived ground truth. (2) A comparison of
agent architectures under one composite rubric, plus a tool-free variant of
that rubric that removes a built-in advantage for tool-using agents. (3)
Breakdowns by category, technique, and difficulty that state which
comparisons are confounded by model choice or by the metric. (4) An account
of how the agents fail, in addition to how often.

\section{Related Work}
\label{sec:related}

\textbf{Embodied LLMs.} SayCan lets an LLM plan for a real robot by proposing
candidate actions in language and re-ranking them with a learned affordance
model \cite{saycan}. PaLM-E takes images, robot state, and text in a single
multimodal model \cite{palme}, and RT-2 emits actions as text tokens,
inheriting knowledge from web-scale pretraining \cite{rt2}. All three need
task-specific training, proprietary data, and coupled hardware, and all are
judged on end-to-end task success. When one fails, the cause could be
physics, perception, or hardware. We remove perception and hardware and test
physical reasoning as a text-only module, using models available through a
standard API.

\textbf{Physics benchmarks.} PIQA showed that language models often miss
scenarios people find obvious \cite{piqa}. GSM8K \cite{gsm8k} and MATH
\cite{math} test multi-step numerical problem solving. Minerva solved a
meaningful share of undergraduate quantitative science problems without
tools, but was sensitive to phrasing and sometimes produced fluent, wrong
derivations \cite{minerva}.

\textbf{Structured reasoning and tools.} Chain-of-thought prompting has a
model write out intermediate steps \cite{cot}, and self-consistency samples
several reasoning paths and aggregates them \cite{selfconsistency}.
Program-of-Thoughts and PAL move arithmetic into an interpreter
\cite{pot,pal}, which suits physics, where one sign error can flip an answer.
Toolformer trains a model to decide when a tool is worth calling
\cite{toolformer}, and ReAct interleaves reasoning with actions \cite{react}.
RAG conditions the output on retrieved documents instead of parametric
memory alone \cite{rag}. Multi-agent debate can improve factuality and
reasoning \cite{debate}, and AutoGen provides shared state, roles, and
turn-taking for building such systems \cite{autogen}. Our multi-agent attempt
broke down in exactly this machinery.

\section{Framework}

\subsection{Dataset}

The 200 cases are spread over ten physics domains that come up repeatedly in
manipulation and locomotion, and over three difficulty levels
(Table~\ref{tab:categories}). Difficulty depends on how many distinct
principles a case needs, not on how complicated the wording is. Level 1
applies one principle once (e.g., $F=ma$), Level 2 chains two or three steps,
and Level 3 combines three or more principles, often with an implicit
constraint. The benchmark is weighted heavily toward the hard end: 158 of the
200 cases are Level 3, 38 are Level 2, and only 4 are Level 1. Multi-Step and
Risk \& Edge Cases consist entirely of Level 3 cases. Category sizes also
vary widely, from 7 cases (Rotation \& Torque) to 40 (Mechanics \& Motion),
which matters when reading the per-category results.

\begin{table}[t]
\centering
\caption{Cases per category and difficulty level.}
\label{tab:categories}
\footnotesize
\begin{tabular}{lcccc}
\toprule
Category & Cases & L1 & L2 & L3 \\
\midrule
Mechanics \& Motion        & 40 & 4 & 11 & 25 \\
Force \& Grip              & 20 & 0 &  6 & 14 \\
Trajectory \& Dynamics     & 20 & 0 &  6 & 14 \\
Fluids \& Pouring          & 20 & 0 &  4 & 16 \\
Fluids \& Spills           & 20 & 0 &  3 & 17 \\
Elasticity \& Deformation  & 19 & 0 &  5 & 14 \\
Rotation \& Torque         &  7 & 0 &  2 &  5 \\
Energy \& Heat             & 13 & 0 &  1 & 12 \\
Multi-Step                 & 11 & 0 &  0 & 11 \\
Risk \& Edge Cases         & 30 & 0 &  0 & 30 \\
\midrule
Total                      & 200 & 4 & 38 & 158 \\
\bottomrule
\end{tabular}
\end{table}

There are four answer formats, so that the benchmark is not only a numeric
quiz: \emph{multiple choice} for conceptual understanding;
\emph{qualitative open-ended} motion predictions (does the box slide, tip, or
stay put); \emph{quantitative open-ended} questions that need a number with
units; and \emph{robot instructions}, step-by-step control commands with
explicit constraints such as joint speeds and safety margins. Ground truth
for every case comes from an analytic derivation in classical mechanics or
thermodynamics, not from simulator output or crowd labels. Each derivation
was checked by hand for units and for limiting cases such as zero friction
and zero mass.

\subsection{Agent Architectures}
\label{sec:agents}

We specified nine agents (Table~\ref{tab:agents}): simple baselines, prompt
engineering, a multi-agent debate system, and three kinds of tool
augmentation. Seven are scored. A5 (multi-agent) is excluded because it did
not run reliably (Section~\ref{sec:failure}). A4 (example-prompted) was scored
only in an earlier development run and is not part of the final evaluation,
which covers the seven agents A1, A2, A3, A6, A7, A8, and A9. After pilot
runs, we chose the GPT-5 family for most tool-augmented agents because it
handled multi-step physics more reliably. GPT-4o stayed on cost grounds for
the vanilla baseline A1 and the chain-of-thought agent A3, and those results
are reported as run, not repeated on the newer model. A7 uses GPT-5 as its
primary model, with GPT-4o-mini as the fallback for its code-execution step.
Because A1 and A3 use a different model from A2 and A6--A9, some technique
comparisons below are confounded with model choice, and we say so where it
applies.

\begin{table}[t]
\centering
\caption{The nine agents. A4 and A5 are not scored.}
\label{tab:agents}
\footnotesize
\setlength{\tabcolsep}{4pt}
\begin{tabular}{llll}
\toprule
ID & Name & Model & Key technique / tools \\
\midrule
A1 & Vanilla           & GPT-4o   & Direct single-call inference \\
A2 & Reasoning         & GPT-5.1  & Native internal reasoning (hidden) \\
A3 & Chain-of-Thought  & GPT-4o   & Explicit CoT scaffolding \\
A4 & Example-Prompted  & GPT-5.1  & Few-shot worked examples \\
A5 & Multi-Agent       & GPT-5.1  & AutoGen 3-stage debate (failed) \\
A6 & RAG Physics       & GPT-5.1  & 21,600-entry physics KB \\
A7 & Python Tools      & GPT-5 & Sandboxed code execution \\
A8 & Simulation        & PyBullet & Physics engine (non-LLM) \\
A9 & Final Capstone    & GPT-5.1  & Hybrid RAG + Python \\
\bottomrule
\end{tabular}

\end{table}

\textbf{Baselines (A1, A2).} A1 is the floor: GPT-4o, a short system prompt,
and a JSON description of the scenario, with no scaffolding, examples, or
captured reasoning trace. A2 uses GPT-5.1's built-in reasoning without
exposing it, which separates ``the model reasons internally'' from ``the
reasoning is visible and can be scored.''

\textbf{Prompt-engineered (A3, A4).} A3 follows a five-stage template
\cite{cot,selfconsistency}: list knowns, unknowns, and units; identify the
relevant principle; apply the formulas; calculate step by step; sanity-check
the result. Five worked examples show the structure, and the whole trace is
exposed. A4 instead uses category-specific worked examples that run from
formula selection through unit checking to a robot instruction.

\textbf{Multi-agent (A5).} A5 is a three-stage AutoGen pipeline \cite{autogen}
modeled on debate-style setups \cite{debate}. A \emph{Solver} answers, a
\emph{Critic} looks for physics errors and missing constraints, and a
\emph{Refiner} folds in the critique. Context was not passed correctly
between the roles, so A5 is left out of the quantitative results.

\textbf{Tool-augmented (A6--A8).} A6 gives GPT-5.1 a knowledge base of more
than 21,600 curated entries covering mechanics, thermodynamics, fluids,
elasticity, rotation, and energy: formulas, constants such as
$g=9.81\,\mathrm{m/s^2}$, friction coefficients, and unit conversions. Each
case is embedded, compared with the base by cosine similarity, and the top
five matches are added to the prompt \cite{rag}. A7 lets the model write and
run Python, following program-aided reasoning \cite{pot,pal}. Code between
\texttt{<<<PY>>>} delimiters runs in a sandbox limited to \texttt{math},
\texttt{numpy}, and \texttt{sympy}, and the output is fed back into the
reasoning trace. A8 is the only non-LLM agent. A rule-based classifier sends
each case to a category-specific PyBullet \cite{pybullet} simulation, with
parameters pulled from the text by pattern matching. Its numeric output is
turned into language by a template step, so on qualitative and instruction
cases its text-based scores reflect that template rather than any reasoning
process. We therefore treat A8 as a reference point, separate from the LLM
agents.

\textbf{Hybrid capstone (A9).} A9 combines the techniques that worked, in six
stages: (1) problem comprehension (knowns, unknowns, units, goal); (2)
physics recall through RAG; (3) step-by-step symbolic derivation; (4)
optional Python execution for error-prone calculations; (5) a sanity check
on order of magnitude, limiting cases, and signs; (6) structured JSON
extraction of the answer and any robot instructions. A9 decides for each case
whether Python is needed, and tags its tool use with markers such as
\texttt{[RAG]} and \texttt{[PY]} so it can be audited later. A GPT-4o
fallback is used only on rate limits or API errors.

\subsection{Evaluation Metrics}
\label{sec:metrics}

Each prediction receives one weighted composite,
\begin{equation}
S_{\text{total}} = 0.20 S_{\text{num}} + 0.15 S_{\text{mot}}
+ 0.40 S_{\text{reas}} + 0.25 S_{\text{tool}} - P,
\end{equation}
where $P$ penalizes execution failures and malformed outputs. Reasoning
carries the largest weight on purpose. A correct number from a process that
would not generalize is worth less to a robot than it looks.

Quantitative answers are scored by relative error
$\varepsilon = |s^{\text{pred}} - s^{\star}| / |s^{\star}|$: full credit for
$\varepsilon \le 0.05$, graduated partial credit from 5\% to 50\%, and none
beyond that. Vector quantities are scored per component and averaged. Motion
predictions ($S_{\text{mot}}$) combine direction matching (40\%; is the sign
of velocity or acceleration right), motion-label agreement (30\%; overlap in
terms such as ``slides,'' ``tips,'' or ``oscillates''), and TF-IDF cosine
similarity to the reference description (30\%). Reasoning traces
($S_{\text{reas}}$) average six binary checks: structural markers (20\%),
the relevant formula named (25\%), consistent units (20\%), separated steps
(15\%), visible intermediate arithmetic (10\%), and an explicit sanity check
(10\%). Tool usage ($S_{\text{tool}}$) gives +0.45 for a successful Python
execution, +0.45 for a successful RAG retrieval, and a +0.25 bonus for both
in one case. A failed tool call costs $-0.15$.

Two features of this rubric affect how the results should be read. First,
only agents with tools can earn $S_{\text{tool}}$, so a quarter of the score
is out of reach for prompt-only agents, and the hybrid bonus rewards using
both tools by design. Second, $S_{\text{reas}}$ scores the \emph{visible}
trace, so an agent that reasons internally without exposing anything (A2)
loses on that term however well it reasons. We keep the composite because
process quality is what an operator would want to audit before a robot acts.
We also report a \emph{tool-free composite} that drops $S_{\text{tool}}$ and
renormalizes the other weights,
\begin{equation}
S_{\text{tool-free}} = \frac{0.20 S_{\text{num}} + 0.15 S_{\text{mot}}
+ 0.40 S_{\text{reas}}}{0.75}.
\end{equation}
It is computed from each agent's mean component scores. This ignores $P$,
which is small: recomputing the composite from the component means matches
the reported overall score to within 0.004 for every agent.

\subsection{Procedure}

Each agent ran once on all 200 cases, with a fixed random seed where the API
allows one. Predictions were logged in a common JSON schema covering numeric
answers, qualitative descriptions, and robot instructions, and scores were
aggregated by agent, category, difficulty, and answer format. We report
descriptive statistics only (means, ranks, relative improvements). There are
no repeated trials and no inferential tests, so \emph{we have no confidence
intervals or run-to-run variance}. For that reason we do not draw
conclusions from differences of a few hundredths in composite score, and we
treat the category-level patterns as tentative. Everything ran on one
machine (Intel i7-12700K, 32\,GB RAM) with all LLM calls through the OpenAI
API. The run took about 18 hours of wall-clock time and produced 1,400
predictions (200 cases for each of seven scored agents). Runtime and token
cost were much higher for the CoT and tool-augmented agents.

\section{Results}

\subsection{Overall Performance}

Table~\ref{tab:overall} gives the leaderboard. Its columns are the four parts of the
score: \emph{Numeric} (are the numbers right), \emph{Motion} (is the predicted
motion right), \emph{Reasoning} (how complete the shown working is), and
\emph{Tool use} (did the agent use its tools successfully). The
three best LLM agents all use external tools, and no prompt-only agent gets
close. A9 is first at 0.676, about 4.3 times the vanilla baseline's 0.157.
Its lead over the Python-only A7 is 1.8 points (0.676 versus 0.658), and
Section~\ref{sec:decomp} shows that this lead disappears when the tool term
is removed. A8 sits in its own block because its text-based scores are not
comparable with those of the LLM agents (Section~\ref{sec:agents}).

\begin{table}[t]
\centering
\caption{Agent scores (single run). Bold is the best LLM agent in each
column. Tool-free is the overall score with the tool term removed.}
\label{tab:overall}
\footnotesize
\setlength{\tabcolsep}{2.5pt}
\begin{tabular}{lcccccc}
\toprule
Agent & Overall & Tool-free & Numeric & Motion & Reasoning & Tool use \\
\midrule
A9 Hybrid       & \textbf{0.676} & \textbf{0.685} & 0.802 & 0.635 & \textbf{0.645} & \textbf{0.650} \\
A7 Python & 0.658 & 0.682 & 0.807 & \textbf{0.650} & 0.631 & 0.587 \\
A6 RAG & 0.548 & 0.638 & \textbf{0.811} & 0.648 & 0.548 & 0.277 \\
A3 CoT          & 0.386 & 0.487 & 0.284 & 0.401 & 0.620 & 0.101 \\
A2 Reasoning    & 0.278 & 0.361 & 0.685 & 0.570 & 0.120 & 0.034 \\
A1 Vanilla      & 0.157 & 0.205 & 0.264 & 0.376 & 0.112 & 0.014 \\
\midrule
\multicolumn{7}{l}{\emph{Non-LLM reference}} \\
A8 Simulation  & 0.378 & 0.482 & 0.652 & 0.566 & 0.366 & 0.065 \\
\midrule
A4, A5 & \multicolumn{6}{l}{not scored (Sections~\ref{sec:agents}, \ref{sec:failure})} \\
\bottomrule
\end{tabular}
\end{table}

The reasoning component, at 40\% of the composite, separates the agents most.
A9 has the highest reasoning score (0.645), and both baselines are near or
below 0.12. A3 shows the limit of that component: its reasoning score (0.620)
is close to the tool-using agents, while its numeric accuracy (0.284) barely
clears the vanilla floor. Scaffolding can produce an organized derivation,
but it does not make the arithmetic correct. A6 and A7 do edge out A9 on
numeric accuracy (0.811 and 0.807 versus 0.802), a difference a single run
cannot resolve.

\subsection{What Drives the A9--A7 Margin?}
\label{sec:decomp}

The composite is linear, so the difference between two agents splits exactly
into weighted differences of components. For A9 versus A7 (total $+0.018$)
the pieces are: tool usage $+0.016$, reasoning $+0.006$, numeric $-0.001$,
motion $-0.002$. The tool term alone is larger than the whole margin. On the
three task-quality components the agents are within 0.015 of each other, and
A7 is ahead on two. Without the tool term (Table~\ref{tab:overall}), A9 and
A7 score 0.685 and 0.682, which we cannot tell apart from run-to-run noise,
and the gain over vanilla falls from 4.3$\times$ to 3.3$\times$ for both.

The same split explains the step from A6 to A7. The overall gain of $+0.110$
comes mostly from the tool term ($+0.078$, from 0.277 to 0.587) and from
reasoning ($+0.033$). Numeric accuracy is flat ($-0.001$). On the tool-free
composite the gap shrinks to 0.044 (0.682 versus 0.638). We therefore do not
claim that retrieval and code execution add up. The composite's evidence for
that comes from a term that rewards the combination by construction, and on
the task-quality components the hybrid is no better than Python alone. A
weaker claim does hold up: tool-augmented agents beat prompt-only agents on
the tool-free composite too (0.638--0.685 versus 0.205--0.487 for A1--A3).

\subsection{Performance by Physics Category}

Table~\ref{tab:category} lists category scores for A9, A7, and A6, with the
mean over all seven scored agents. By that pooled mean the easiest categories
are Mechanics \& Motion (0.467), Multi-Step (0.457), and Trajectory \&
Dynamics (0.455). The hardest are Fluids \& Pouring (0.406), Elasticity \&
Deformation (0.412), and Force \& Grip (0.422). The full range is only 0.06,
and the pooled mean mixes agents of very different strength, so we take it as
a rough guide only.

\begin{table}[t]
\centering
\caption{Scores by category. $n$ is the number of cases; Mean is over all
seven scored agents. Bold is the best of the three.}
\label{tab:category}
\footnotesize
\setlength{\tabcolsep}{4.5pt}
\begin{tabular}{lccccc}
\toprule
Category & $n$ & A9 & A7 & A6 & Mean \\
\midrule
Multi-Step                 & 11 & 0.776 & \textbf{0.780} & 0.650 & 0.457 \\
Fluids \& Spills           & 20 & 0.758 & \textbf{0.762} & 0.645 & 0.432 \\
Mechanics \& Motion        & 40 & \textbf{0.754} & 0.740 & 0.625 & 0.467 \\
Energy \& Heat             & 13 & \textbf{0.729} & 0.701 & 0.610 & 0.455 \\
Trajectory \& Dynamics     & 20 & \textbf{0.727} & 0.710 & 0.641 & 0.455 \\
Rotation \& Torque         & 7 & \textbf{0.684} & 0.671 & 0.588 & 0.441 \\
Fluids \& Pouring          & 20 & 0.661 & \textbf{0.665} & 0.555 & 0.406 \\
Elasticity \& Deform.      & 19 & \textbf{0.638} & 0.625 & 0.541 & 0.412 \\
Force \& Grip              & 20 & 0.633 & \textbf{0.637} & 0.580 & 0.422 \\
Risk \& Edge Cases         & 30 & 0.573 & \textbf{0.578} & 0.512 & 0.428 \\
\bottomrule
\end{tabular}
\end{table}

The two strongest agents, which matter most in practice, tell a different
story. Risk \& Edge Cases is the lowest category for both (0.573 and 0.578),
followed by Force \& Grip and Elasticity \& Deformation. Multi-Step is the
\emph{highest} category for both (0.780 and 0.776), although all 11 of its
cases are Level 3, and Fluids \& Spills is second. Chaining several
principles is not by itself what makes a problem hard here, though with only
11 Multi-Step cases (and 7 in Rotation \& Torque) these two categories are the
least certain rows in the table. The weak spots are
safety-critical edge cases, contact-force constraints, and elastic
deformation. Fluids \& Pouring, last by the pooled mean, is only mid-table for
the top two agents.

A9 and A7 each lead in five of the ten categories. The gap is 0.028 at most
(Energy \& Heat) and 0.005 or less in five categories. We do not read this as
specialization, for example retrieval for rigid-body problems and code for
numeric constraints, because single runs cannot support that reading. A6 is
third everywhere, so retrieval alone gives steady but lower performance.

\subsection{Technique Effectiveness}

Overall scores improve over the vanilla baseline by 77\% for hidden reasoning
(A2), 146\% for chain-of-thought (A3), 249\% for RAG (A6), 319\% for Python
(A7), and 331\% for the hybrid (A9). These figures mix the effects of
technique, model, and rubric, so we take the controlled comparisons one at a
time.

\emph{Visible CoT (A3 vs.\ A1, same model).} This is the cleanest
comparison. CoT raises the overall score from 0.157 to 0.386, but nearly all
of the gain is in the reasoning component (0.112 to 0.620). Numeric accuracy
barely moves (0.264 to 0.284).

\emph{Hidden vs.\ visible reasoning (A2 vs.\ A3).} The two differ in model as
well as technique. A3 scores higher overall (0.386 versus 0.278), yet A2 has
much higher numeric accuracy (0.685 versus 0.284) and motion score (0.570
versus 0.401). A3 wins because $S_{\text{reas}}$ rewards an exposed trace,
which A2 does not produce. This supports the practical point that a visible
trace can be audited before a robot acts on it. It does not show that visible
reasoning improves physical accuracy, and on numeric accuracy the ranking
reverses.

\emph{Retrieval (A6 vs.\ A2, same model).} Retrieval raises numeric accuracy
from 0.685 to 0.811 and motion from 0.570 to 0.648. The reasoning score also
rises, from 0.120 to 0.548, but part of that comes from A6 exposing a trace
and A2 not doing so. The numeric and motion gains are the cleaner evidence.
Comparing A6 with A3 (0.811 versus 0.284) looks like a test of retrieval but
is not one, since A3 runs on the weaker GPT-4o. A2 reaches 0.685 with no
retrieval at all, so most of that gap is probably model quality.

\emph{Python (A7 vs.\ A6) and the hybrid (A9 vs.\ A7).} As
Section~\ref{sec:decomp} shows, the 11-point gain from A6 to A7 (20\%
relative) is mostly the tool term and the reasoning score, not numeric
accuracy. A9 and A7 are indistinguishable on the tool-free composite.

Tool use looked like this. A6 retrieved 4.2 knowledge-base entries per case
on average, with a 92\% retrieval success rate. A retrieval counts as successful when at least one of the top five entries contains the principle or formula the case needs and is relevant enough to support the agent's reasoning. A7 ran code in 78\% of cases (median script length 12 lines),
most often for quadratic kinematics, numeric energy integration, and vector
arithmetic on forces and torques. A9 used RAG in 89\% of cases, Python in
72\%, and both in 68\%, so the hybrid bonus applied in 136 of 200 cases.

\subsection{Failure Modes and Difficulty Scaling}
\label{sec:failure}

The two baselines fail in predictable ways. Of their errors, 42\% come from
choosing the wrong formula, 31\% from arithmetic, and 18\% from unit
inconsistencies such as silently mixing m/s and km/h. The tool-augmented
agents fail at a higher level: 65\% of their errors are constraints that were
missed entirely, such as nonzero kinetic friction or an implicit torque limit;
22\% come from simplifications in the simulator (A8's step size and contact
model); and 13\% are genuine edge cases such as division by a near-zero mass.
Some gaps show up in nearly every agent: incomplete decomposition, such as
missing tension or drag (27\% of cases); causal errors, treating correlation
as causation (19\%); and constraint violations, such as a gripper force above
a stated limit (15\%). We did not check whether these error types persist on
other benchmarks.

The AutoGen debate system \cite{autogen} failed for a mundane reason.
Context was not shared properly between Solver, Critic, and Refiner, so the
last two often worked from unrelated information, and only 8 of 200 cases
finished with a usable result. This tells us about the difficulty of
orchestrating multi-agent state, not about whether debate helps, since
earlier work reports gains when the setup is threaded correctly
\cite{debate}. It does show how quickly engineering overhead can swallow the
benefit of an idea.

Case \texttt{fg\_014} (Force \& Grip) shows the difference between agents:
\emph{a gripper must lift a 0.8\,kg book with $\mu_s=0.4$; what minimum
normal force is needed?} A1 answers ``apply 8\,N,'' mistaking the book's
weight for the normal force and never using friction. A6 and A9 both compute
$F_f = mg = 7.85\,\mathrm{N}$ and then, from $F_f=\mu_s F_N$, obtain
$F_N = 7.85/0.4 = 19.6\,\mathrm{N}$. Both are correct, but A9's trace writes
the constraint $\mu_s F_N \ge 7.85$ explicitly and calls Python for the
division, so the answer is tied to a constraint someone can check.

Scores fall as difficulty rises for every agent, at different rates. A9 loses
about 25\% of its score from Level 1 to Level 3. A7 and A9 keep roughly
74--75\% of their Level 1 performance at Level 3, against about 36\% for the
vanilla baseline, and A3 keeps 53\% against 40\% for A2 (measured on the
composite, which rewards A3's visible trace). These ratios need a warning: the
benchmark has only 4 Level 1 cases, so each Level 1 average rests on a handful
of predictions and the ratios are very noisy. We present them as
illustrative, not as evidence about how architectures scale with difficulty. A
proper test needs a benchmark with more Level 1 and Level 2 cases.

\section{Discussion}

We draw four tentative lessons. First, tool-augmented agents with an exposed
derivation beat prompt-only agents on both the full and the tool-free
composite, and a visible trace can be audited before a robot acts. Second,
the two tools help in different ways. Retrieval improved numeric and motion
accuracy over the same model without it (A6 vs.\ A2), which fits the idea
that it fixes wrong formulas and constants, the errors code execution is least
able to catch. Code execution helped mainly the process components of the
rubric, since numeric accuracy did not change between A6 and A7. Third,
stacking retrieval on code execution showed no benefit beyond the tool term
that rewards it, so a second tool should be justified by a task-quality
metric instead of the composite. Fourth, the weakest categories for the
strongest agents are safety-critical edge cases, grip-force constraints, and
elastic deformation, which are the places where a confident wrong answer costs
a robot the most.

\textbf{Limitations.} We tested only two models, both from one vendor (GPT-4o
and GPT-5.1). With so few models we cannot separate what belongs to an
architecture from the strengths and weaknesses of these particular models, and
technique is partly confounded with model (A1 and A3 versus the rest). The benchmark data are not released. Whether
the patterns hold for other model families or for open-weight models is open.
All results are single-run point estimates with no variance, so small margins
such as the 0.018 between A9 and A7, and the category differences, should not
be over-read. The benchmark is skewed toward Level 3 (158 of 200 cases) and its categories
range from 7 to 40 cases, so difficulty-scaling and small-category results are
weak evidence. The composite favors tool use and visible traces by design, and
its weights are one reasonable choice among many. A4 was not scored and A5
failed for an implementation reason, so the multi-agent result is inconclusive,
not negative. Ground truth is analytic, so sensor noise, unmodeled friction,
and mechanical compliance are outside the benchmark. A8's text-based scores
are heuristic and not comparable with the LLM agents.

\textbf{Reproducibility.} The scoring formulas and weights are in
Section~\ref{sec:metrics}, and the agent designs are described in
Section~\ref{sec:agents}. The benchmark cases, prompts, and knowledge base are
not publicly released, so the results cannot currently be reproduced by
others.

\textbf{Future work.} The next steps are repeated runs with variance for the
top agents; a model-matched ablation that uses one base model for every agent;
other model families; more coverage of contact mechanics, deformable bodies,
granular media, and multi-phase flow; tests of the best agents on a real robot,
which is the real check on whether text-only reasoning transfers
\cite{domainrand}; a corrected multi-agent system \cite{debate,autogen}; and
a human baseline on the same 200 cases.

\section{Conclusion}

On 200 robotics-oriented physics problems, LLM agents with tools and a
visible derivation clearly outperform prompt-only agents: 0.676 versus 0.157
on the full composite for the best and worst agents, and 0.685 versus 0.205 on
the tool-free version. We could not show that combining retrieval with code
execution beats code execution alone. The hybrid's 0.018 lead is smaller than
the contribution of a rubric term that rewards the combination, and single
runs cannot settle the rest. The most consistent weaknesses are
safety-critical edge cases, grip-force constraints, and elastic deformation,
while multi-step problems were among the easiest. Deciding which of these
patterns belong to the architectures and which to the two models we tested
will take repeated runs and other model families. As LLMs move into robotic
systems, knowing where they fail at physics will matter for building robots
that are safe around people.


\end{document}